\pdfoutput=1

\documentclass[11pt]{article}

\usepackage{acl}

\usepackage{times}
\usepackage{latexsym}

\usepackage[T1]{fontenc}

\usepackage[utf8]{inputenc}

\usepackage{microtype}

\usepackage{inconsolata}

\usepackage{graphicx}

\usepackage{lipsum}  
\usepackage{tabularx}
\usepackage{booktabs}

\usepackage{microtype}
\usepackage{type1cm}
\usepackage[american]{babel}
\usepackage{amssymb}
\usepackage{amsmath}
\usepackage{multirow}
\usepackage{xspace}
\DeclareMathAlphabet{\mathcalbf}{OMS}{pzc}{b}{n}
\usepackage{enumitem}
\usepackage{colortbl}
\usepackage{pifont}

\RequirePackage{color}
\definecolor{darkgray}{gray}{0.40}
\definecolor{mediumgray}{gray}{0.60}
\definecolor{lightgray}{gray}{0.95}
\definecolor{ultralightgray}{gray}{0.98}
\definecolor{forestgreen}{rgb}{0.133, 0.545, 0.133}
\definecolor{orange}{rgb}{1, 0.86, 0.74}
\definecolor{lightergreen}{rgb}{0.95, 1, 0.88}

\usepackage{graphicx}
\DeclareGraphicsExtensions{.pdf,.ai,.jpg,.png}
\setkeys{Gin}{pagebox=artbox}
\graphicspath{{./}}

\newcommand{\bsfigure}[3][]{%
    \begin{figure}[t]
        \centering
        \includegraphics[#1]{#2}
        \caption{#3}\label{#2}%
    \end{figure}
}

\newcommand{\hwfigure}[3][t!]{%
    \begin{figure*}[#1]
        \centering
        \includegraphics[scale=1.0]{#2}
        \caption{#3}\label{#2}%
    \end{figure*}
}

\newcommand{\bspubtag}{
	\vspace*{-18.6cm}\hspace*{-0.5cm}
	{\fontsize{6}{8}\selectfont%
		\renewcommand{\arraystretch}{0.9}
		\begin{tabular}{l}
			Accepted to: Conference of the European Chapter of the Association for Computational Linguistics (EACL 2027)
		\end{tabular}
}}

\RequirePackage{type1cm}
\RequirePackage{color}
\RequirePackage{soul}
\setstcolor{blue}
\definecolor{violet}{rgb}{0.5,0.0,0.5}

\newsavebox\bscombox
\newcommand{\bscom}[3][]{%
    \sbox{\bscombox}{\fontsize{8}{9}\selectfont#1#2#3}
    \noindent
    \st{#2}{\selectfont
        \color{blue}#3\ifx\\#1\\\else{\fontsize{8}{9}\selectfont\color{violet}[#1]}\fi
    }
}

\usepackage{tikz}

\begin{document}

\title{Less Is More: \\ Generating High-Impact Essay Feedback via Ranked LLM Revisions}




\author{
	Maja Stahl \\
	Leibniz University Hannover \\
	\texttt{m.stahl@ai.uni-hannover.de} \And
	Leon Biermann\\
	Leibniz University Hannover \\
	\texttt{biermann.leon@outlook.de} \AND
	Henning Wachsmuth \\
	Leibniz University Hannover, L3S Research Center \\
	\texttt{h.wachsmuth@ai.uni-hannover.de}
}




\date{}

\maketitle

\begin{abstract}
Large language models can generate individualized feedback on essays, but simple prompting often yields overwhelming, unprioritized advice that students struggle to act on, thereby limiting the feedback's impact. Acknowledging that students have limited bandwidth for extensive revisions, we propose a multi-step generation approach that produces high-impact feedback by ``reverse-engineering'' targeted essay revisions: Rather than generating feedback directly, our approach first performs a structured essay analysis across 15 quality criteria to identify distinct quality issues, which then guide the generation of issue-specific candidate revisions. We rank these revisions using an objective that maximizes predicted quality improvement while minimizing textual edits, thereby isolating the highest-impact changes. We then synthesize the final feedback by deriving it from the textual differences between the original essay and its best-ranked revision. Evaluations using both LLM-simulated student revisions and human annotation demonstrate that our approach generates helpful, prioritized, and manageable feedback that outperforms baselines that generate feedback directly.
\end{abstract}

\bspubtag
\vspace*{17.6cm}\hspace*{0.5cm}

\section{Introduction}
\label{sec:introduction}

\bsfigure{feedback-example}{
Example essay from \citet{stahl-etal-2024-school} (translated from German; original in Appendix~\ref{app:example-originals}). The ribbon icon shows the predicted essay score, and the shield icon the proportion of the essay preserved. Both revisions raise the score from 2 to 3, but our approach fixes the highest-impact issue while preserving .66 of the essay, compared to only .32 for the direct feedback baseline.
}

Writing feedback helps students improve their texts only if they engage with it and act on it, which cannot be taken for granted: Some students disengage from feedback entirely, explicitly citing low motivation and an unwillingness to invest additional effort as reasons for ignoring it \cite{lipnevich-etal-2025-unheard}. While the engagement with feedback also depends on sociodemographic factors such as age \cite{rezat:2025}, even among those who do engage, studies show that many students default to superficial, linear readings of feedback rather than critically integrating it with their own text, yielding only minor revisions \cite{bouwer-dirkx-2023-eye-mind}. The cognitive load a revision task demands is associated with whether a student will actually apply it \cite{rybicki-etal-2024-revise}. Individualized, effort-aware feedback from teachers is costly to produce at scale, though. Generating feedback with large language models (LLMs) offers a scalable alternative for writing guidance \cite{kasneci-etal-2023-chatgpt}, provided this guidance takes into account the limited effort that students may be willing to invest in revision.

For essays specifically, instruction-tuned LLMs have enabled a shift from surface-level guidance on individual sentences \cite{nagata-2019-toward,han-etal-2019-level} toward open-ended, prompt-based feedback generation \cite{stahl-etal-2024-exploring}. However, simply prompting an LLM to directly generate feedback on an essay tends to work against limiting the effort: LLMs frequently fail to prioritize the most critical issues \cite{behzad-etal-2024-leaf,rashkin-etal-2025-help}, thereby often overwhelming students with more suggestions than they can reasonably act on \cite{peltzer-etal-2025-effects}. Recent work addresses this issue by filtering feedback with automated quality classifiers \cite{chu-etal-2026-feedeval,qian-etal-2026-dean}, or by linking feedback to simulated author revisions via preference optimization \cite{nair-etal-2024-closing,wu-etal-2026-rbtact}, but these approaches require training dedicated evaluators or ground-truth essay revision data that is not publicly available. Moreover, none of them explicitly optimizes for 
the extent of required edits. Directly prompting an LLM thus remains the default strategy, despite producing feedback that many students are unlikely to fully act on.

In this paper, we study how to generate essay feedback that students can act on with manageable effort, without requiring ground-truth revision data or model fine-tuning. Rather than generating feedback directly, we ``reverse-engineer'' it from a targeted, high-impact revision: 
We first identify quality issues in the essay, generate candidate revisions addressing them, and then rank these candidates by an edit-efficiency objective that rewards quality gains achieved through minimal textual change, favoring impactful revisions that students are more likely to apply. Feedback is then derived from the difference between the original essay and its best-ranked revision, directing the student toward the highest-impact change. Figure~\ref{feedback-example} shows an example where 
our approach matches the direct feedback baseline's quality gains with far fewer text edits.

We evaluate our approach on a German school student essay corpus \cite{stahl-etal-2024-school} across two age groups and two LLMs, combining automatic metrics and LLM-simulated student revisions with a human evaluation study. We find that our approach yields more helpful, prioritized, and manageable feedback than direct-generation baselines, with quality gains that accumulate when applied iteratively in multiple rounds of revisions.

Altogether, this paper's main contributions are:%
\footnote{Our experiment code is available at \url{https://github.com/webis-de/EACL-27}.}
\begin{itemize}
    \setlength{\itemsep}{-2pt}
    \item A high-impact objective for essay feedback that prioritizes yielding large predicted quality improvements with minimal textual change.
    \item A training-free approach that generates high-impact revisions of an essay and derives feedback from their difference to the essay.
    \item Empirical evidence that our approach outperforms direct-generation baselines in helpfulness, prioritization, and manageability.
\end{itemize}
\section{Related Work}

Early computational writing assistance largely targets three task categories: scoring essay quality, detecting and correcting surface-level errors, and offering localized guidance. The first category evaluates essay quality either holistically or along specific criteria \citep{ke-etal-2019-survey}. The second focuses on explicit corrections, ranging from grammatical error detection \citep{leacock-etal-2014-automated, bryant-etal-2023-grammatical} to expert-crafted rules targeting argumentative structure \citep{stab-2017-argumentative, wambsganss-etal-2020-adaptive}. While these first two approaches reliably assess text or flag specific errors, they do not explain why an issue matters or how a writer might fix it. The third category addresses exactly this gap: \citet{nagata-2019-toward} generates natural-language comments justifying why a sentence is flawed, and \citet{han-etal-2019-level} produce localized revision suggestions to raise sentence-level proficiency. Our approach departs from all three lines of work by identifying and communicating the issue with the greatest impact on overall quality at the essay level.

The rise of instruction-tuned LLMs has enabled open-ended, prompt-based feedback generation \citep{kasneci-etal-2023-chatgpt,rashkin-etal-2025-help}. Using chain-of-thought-inspired prompting, \citet{stahl-etal-2024-exploring} demonstrate that tackling essay scoring and feedback generation jointly improves automated scoring performance, suggesting that quality signals and feedback generation can be mutually reinforcing. While such feedback can improve student revisions \citep{meyer-etal-2024-using}, recent evaluations reveal persistent limitations: models frequently default to generic, repetitive comments \citep{wet-etal-2025-can}, hallucinate errors \citep{behzad-etal-2024-leaf}, and fail to prioritize the most critical issues \citep{rashkin-etal-2025-help, behzad-etal-2024-leaf}, which can overwhelm learners with more advice than they can act on \citep{peltzer-etal-2025-effects}. Rather than prompting for feedback directly, our approach targets this prioritization and manageability gap explicitly: it first determines the highest-impact revision based on issues identified in the original essay, before deriving feedback from 
its difference to the original.

Other works generate feedback from automated quality signals rather than explicitly ranking revisions, as we do. Among these, \citet{chu-etal-2026-feedeval} select the highest-quality feedback among sampled candidates using classifiers fine-tuned on pedagogical dimensions (specificity, helpfulness, validity), while \citet{qian-etal-2026-dean} train similar evaluators to reject low-quality feedback for university assignments. Both require fine-tuning dedicated evaluators and operate over feedback candidates rather than revisions. Instead, \citet{xia-etal-2026-psyscore} adapt feedback to a modeled learner: a trained item-response-theory scorer estimates ability and maps it to one of three pedagogical strategies. Our ranking step, by contrast, operates on candidate revisions rather than feedback. Furthermore, we explicitly balance quality improvement against edit scope -- an objective absent from all three previous works. Unlike self-refinement and reflection methods \citep{madaan-etal-2023-selfrefine,shinn-etal-2023-reflexion}, which would refine the feedback text itself, we derive feedback from a ranked essay revision.

Most closely related to our approach, \citet{nair-etal-2024-closing} also link feedback generation to essay revisions by training a feedback generator via preference optimization, using an LLM-based student simulator, that is fine-tuned on real student revision data, to estimate revision quality as a training signal. Unfortunately, this revision data is not publicly available. A similar paradigm has recently been applied to peer reviewing, where \citet{wu-etal-2026-rbtact} use real author rebuttals as an implicit preference signal to train actionable review generators via DPO \cite{rafailov-etal-2024-direct}. In both cases, once trained, the model generates feedback directly, without an explicit revision or ranking step at inference time. Our approach instead requires no ground-truth revision data or model fine-tuning at all: LLM-generated candidate revisions serve as an explicit, ranked intermediate representation at inference time, and feedback is derived from the highest-ranked revision candidate rather than learned indirectly via a trained reward signal.
To our knowledge, we are the first to synthesize feedback from the textual 
essay-revision differences, without requiring 
training data or model fine-tuning.

\section{Approach}
\label{sec:approach}

\hwfigure{approach}{Our approach to essay feedback generation: (1) We analyze the essay to extract quality issues, (2) generate a pool of issue-specific candidate revisions based on the analysis, (3) rank the candidates to select the most impactful revision, and (4) generate high-impact feedback from the difference between the original essay and its best revision.}

This section presents our approach to generating high-impact essay feedback. We hypothesize that generating feedback directly (via simple prompting) is not suitable for balancing the competing constraints of quality improvement and required editing effort. Instead, by framing feedback generation as a revision-guided optimization process, our approach explicitly enforces manageability
and prioritizes edits yielding high score improvements.


\subsection{Problem Definition}

Given an argumentative essay $e$, our goal is to generate high-impact writing feedback $f$. We conceptualize high impact as an edit efficiency objective from the student's perspective: maximizing the resulting improvement in essay quality while minimizing the required editing effort. To achieve this, $f$ must balance two core constraints: (i) \emph{prioritization}, targeting the 
quality issue 
with the highest impact on essay quality, and (ii) \emph{manageability}, ensuring the scope of the required textual changes remains small to avoid overwhelming the student.

\subsection{Overview of the Approach}

Rather than generating the feedback $f$ directly from the essay $e$, we first generate issue-specific essay revisions with high impact on essay quality to serve as a reference for the feedback. As illustrated in Figure \ref{approach}, our approach consists of four steps: (1) We analyze $e$ across 15 quality criteria and extract a structured list of criterion-specific issues. (2) Then, we use these identified issues to generate a set of issue-specific candidate revisions $\{e'_1, e'_2, \ldots\}$. (3) To prioritize manageability, we rank these candidates according to the edit efficiency objective, selecting the single revision $e^*$ that maximizes predicted quality improvement while minimizing text change. (4) We synthesize $f$ from the difference between $e$ and $e^*$ in order to maximize the impact of $f$. In the following, we detail each step.

\subsection{Essay Analysis}

The first step of our approach identifies quality issues in the essay $e$. In particular, we analyze $e$ across 15 quality criteria: We combine the 11 fine-grained subdimensions of argument quality \cite{wachsmuth-etal-2017-computational} with four general writing quality criteria for student essays, which quantify content, structure, relevance, and style \cite{stahl-etal-2024-school}. 
We prompt the LLM 
jointly
for all 15 criteria, rather than 
in separate passes, as we find this reduces duplicate issues raised across criteria. 
Given the essay text and criteria definitions, the LLM generates a structured list of criterion-specific issues (full prompts in Appendix~\ref{app:analysis-prompts}).

\subsection{Revision Generation}

In the second step, we prompt the LLM with the identified issues to generate the pool of candidate essay revisions $\{e'_1, e'_2, \ldots\}$. However, we observe that LLMs that are simply prompted to fix quality issues tend to overwrite the original essay $e$ by fixing all issues at once. 
To prevent this, we bound the scope of each candidate revision $e'$ by limiting the number of issues 
addressed. We propose two variants for grouping 
issues during generation:
\begin{itemize}
\setlength{\itemsep}{-2pt}
\item
\emph{Single.} The LLM generates one candidate revision $e'$ per issue. The rationale is that edits remain more focused 
and $e'$ diverges only to a limited extent from the original essay.
\item
\emph{Grouped.} The LLM generates a candidate revision $e'$ that addresses all issues belonging to the same quality criterion (e.g., 
all style issues). The rationale is that some issues may be too minor 
for isolated feedback, but 
together provide meaningful improvement. 
\end{itemize}
%
Both variants produce 
a diverse pool of issue-specific candidate revisions $\{e'_1, e'_2, \ldots\}$ per essay~$e$. The exact prompts are found in Appendix~\ref{app:revision-prompts}.

\subsection{Revision Ranking}
\label{sec:app:revision}

In the third step, we rank the candidate revisions $\{e'_1, e'_2, \ldots\}$ to identify the revision $e^*$ that most improves quality while preserving the original essay $e$ as much as possible. To achieve this, we first measure the predicted improvement in essay score $\Delta_s$ from a revision. 
Given an essay scoring method $s$, we define improvement as the score difference between candidate revision $e'$ and original essay~$e$:%
\footnote{We instantiate $s$ as the mean score across five independent essay scorers 
for a 
robust quality signal (see Section~\ref{sec:data}).}
\begin{eqnarray*}
    \Delta_s  & := & s(e') - s(e)
\end{eqnarray*}

However, ranking solely by $\Delta_s$ risks favoring extensive, unhelpful rewrites over localized edits. To penalize candidates that alter much of the original text, we measure lexical divergence via word-level normalized edit distance $\hat{d} := d/n_{e'}$, 
where $d$ is the sum of substitutions, deletions, and insertions, and $n_{e'}$ is the word count of $e'$. We then compute the edit efficiency \emph{eff} to rank the revisions:%
\footnote{Since edit distance satisfies $d \leq \max(n_e, n_{e'})$ and revisions are rarely shorter than the original ($n_{e'} \geq n_e$), $\hat{d} \leq 1$ in practice (clamped to 1 in the rare cases where $n_{e'} < n_e$). Given $s \in [s_{\min}, s_{\max}]$ and restricting to $\Delta_s > 0$, it follows that $\Delta_s \in (0, s_{\max} - s_{\min}]$ and $(1 - \hat{d}) \in [0,1]$, bounding $\emph{eff} \in [0, s_{\max} - s_{\min}]$.}%
\begin{eqnarray*}
    \emph{eff} & := & \Delta_s \cdot (1 - \hat{d})
\end{eqnarray*}

By weighting the absolute score improvement against the proportion of preserved text, this measure reflects that the highest-ranked candidate represents the highest-impact revision $e^*$.

\subsection{Feedback Generation}

In the final step, we synthesize natural language feedback that guides the student's own revision process, using the highest-ranked candidate revision $e^*$ identified in the previous step. The LLM is prompted with both the original essay $e$ and $e^*$, and tasked to derive feedback $f$ for $e$ by ``reverse-engineering'' the textual differences between the two: rather than critiquing $e$ directly, the LLM is prompted to infer, from the comparison of $e$ and $e^*$, what was improved and why, and to phrase this as guidance specific enough that the student -- who sees only $f$, never $e^*$ -- could plausibly reconstruct the revision themselves. The prompt explicitly restricts feedback to aspects that were actually changed in $e^*$, rather than open-ended suggestions for improvement. Since $e^*$ aims to improve one or more critical issues from $e$ with minimal changes, $f$ inherits this narrowness: 
Because the model is anchored to a sparse, targeted set of differences rather than the essay as a whole, $f$ addresses these issues specifically instead of surveying the essay broadly, consistent with our goal of producing 
prioritized, manageable
feedback 
that is tied to the most efficient quality 
gains (prompts
in Appendix~\ref{app:feedback-prompts}).

\section{Data}
\label{sec:data}

We conduct our experiments on the German school student essay corpus introduced by \citet{stahl-etal-2024-school}. We opt to focus on this corpus because it uniquely combines (i) expert quality annotations that enable reliable quality scoring, which is required for our edit-efficiency objective; and (ii) essays from two distinct age groups, fifth-graders and ninth-graders, letting us test whether high-impact feedback generalizes across school grade levels. The corpus contains 1,320 argumentative essays written in response to three writing prompts relevant to school students (allocating school funds, resolving peer conflicts, and judging an accident).

Specifically, each essay has been scored on a 7-point scale, from 1 (unsuccessful) to 4 (completely successful) in 0.5 increments, across five quality dimensions: \emph{content}, \emph{structure}, \emph{relevance}, \emph{style}, and \emph{overall quality}. We employ the five quality scorers of \citet{stahl-etal-2024-school}, developed on the training set of the corpus. For a robust and comprehensive quality-improvement signal, we use the mean of all five predicted scores as our essay scoring method $s$ (Section~\ref{sec:app:revision}). Within the essay \emph{analysis} (Step 1 of our approach), we leave out overall quality to avoid redundancy and augment the remaining four criteria with the 11 fine-grained subdimensions of argument quality from \citet{wachsmuth-etal-2017-computational}.

\section{Evaluation}
\label{sec:evaluation}

To assess the effectiveness of our approach, we evaluate each of its four steps subsequently. First, we detail our experimental setup, followed by an evaluation of all intermediate outputs: analysis results, essay revisions, and ranking outcomes. Finally, we conclude with both automatic and human evaluations of the feedback generated.

\subsection{Experimental Setup}
\label{sec:evaluation-setup}

We compare two LLMs as base models for our approach: the widely-used LLaMA-3.3-70B-Instruct \cite{grattafiori-etal-2024-llama3} as well as MiniMax-M2.7 \cite{minimax-etal-2026-minimax}, a large mixture-of-experts model with 230B parameters (10B active per token). To ensure reproducible outputs, we use greedy decoding for LLaMA and set the minimum temperature of 0.1 for MiniMax due to API restrictions. Since LLMs tend to perform better when prompted in English in educational settings \cite{gupta-etal-2025-large}, we prompt the models in English and present the data in German. We evaluate our pipeline on a held-out test set of 10\%, using the original corpus split. 
For MiniMax, no candidate revisions are available for 9 of the 132 test essays, so its \emph{Single} and \emph{Grouped} results cover the remaining 123.
To measure quality improvement ($\Delta_s$), we employ the five quality classifiers introduced in Section~\ref{sec:data}, which utilize mDeBERTa-v3-base \cite{he-etal-2023-deberta} with adapter fusion \cite{pfeiffer-etal-2021-adapterfusion} to predict scores on the corpus' scale from 1 to 4. For our edit distance ($\hat{d}$), we use the Python package \emph{jiwer}, with the revised text as the reference. 
For automatic results, we report 95\% confidence intervals from 10,000 essay-level bootstrap resamples and test paired differences with one-sided Wilcoxon signed-rank tests, Holm-corrected for multiple comparisons.
More details in Appendix~\ref{app:experimental-details}.

\subsection{Essay Analysis}

We perform the essay analysis once per essay with LLaMA-3.3-70B-Instruct and reuse the resulting issues later across both generation models, so that downstream differences in revision, ranking, and feedback results reflect differences in each model's generation and ranking behavior rather than in the extracted issues themselves. We evaluate this analysis step by testing whether the extracted issues reflect genuine writing problems:
If they do, essays that human graders scored lower should exhibit more issues. Indeed, the \emph{issue density} (i.e., issue count normalized by text length) correlates strongly negatively with human-annotated overall quality scores (Spearman's $\rho = -0.59$), decreasing from 0.27 issues per word for low-quality essays (score $\le 1.5$) to just 0.06 for high-quality essays ($\ge 3.0$).
Raw issue counts, in contrast, correlate only weakly ($\rho = -0.21$), as longer -- and typically higher-scoring -- essays naturally accumulate more absolute errors; we therefore rely on issue density.


\subsection{Revision Generation}

Having established above that the extracted issues match human quality judgments, we next evaluate the revisions generated to address them. We compare the following two baselines without prior analysis to our analysis-guided approaches:%
\begin{itemize}
\setlength{\itemsep}{-2pt}
\item
\emph{Base.} Generates a full, unconstrained essay rewrite with no length or edit limit.
\item
\emph{Short.} Constrained to improve the essay with minimal edits (full prompts in Appendix~\ref{app:revision-prompts}).
\end{itemize}

Our approaches contextualize the prompt with either a \emph{single} extracted issue or a \emph{grouped} set of issues from the same quality criterion. For the former, since one revision addresses a single atomic issue, an essay typically yields a candidate pool of roughly 5--12 revisions; for the latter, since issues are collapsed by quality dimension, we cap the pool at 15 candidates per essay -- one each for content, structure, relevance, style and the 11 argument quality dimensions. To compare the approaches, we use our edit efficiency metric \emph{eff} (see Section~\ref{sec:approach}).

Table~\ref{tab:revision-results} shows that the \emph{base} revisions achieve the largest quality gains ($\Delta_s$ of .561 for LLaMA and .641 for MiniMax) but replace the majority of the original text ($\hat{d}$ of .870/.871), yielding the lowest edit efficiency (.063/.070) for both models. Analysis context consistently improves on this: for LLaMA, \emph{Grouped} achieves the highest \emph{eff} (.117), addressing more issues at once for a larger quality gain ($\Delta_s$ = .389) at the cost of more text change ($\hat{d}$ = .568), while \emph{Single} stays more conservative on both ($\Delta_s$ = .316, $\hat{d}$ = .491, \emph{eff} = .106) -- matching our hypothesis that grouping trades focus for scope. 

For MiniMax, \emph{Single} and \emph{Grouped} reach a similar \emph{eff} (.090 and .084, with overlapping 95\% confidence intervals [.070, .110] and [.067, .101]), although \emph{Grouped} reaches the largest quality gain among the analysis-guided approaches ($\Delta_s$ = .443). Since MiniMax revises more aggressively across all settings, grouping issues adds textual changes without improving efficiency. Crucially, readability metrics confirm that our revisions preserve 5th- and 9th-grade writing levels (see Appendix~\ref{app:revision-text-complexity}).

\begin{table}
	\setlength{\tabcolsep}{5pt}
	\centering
	\small 
	\begin{tabular}{llc rrr}
	\toprule
	\bf Model & \bf Approach & \bf Analysis & \bf $\Delta_s$ & \bf $\hat{d}\downarrow$ & \emph{eff} \\
	\midrule
        LLaMA  & Base & \ding{55} & \bf .561 & .870 & .063 \\
                                & Short & \ding{55} & .195 & \bf .369 & .095 \\
                                & Single & \checkmark & .316 & .491 & .106 \\
                                & Grouped &  \checkmark & .389 & .568 & \bf .117 \\
\addlinespace
        MiniMax & Base & \ding{55} & \bf .641 & .871 & .070 \\
                                & Short & \ding{55} & .322 & .684 & .089 \\
                                & Single & \checkmark & .386 & \bf .602 & \bf .090 \\
                                & Grouped & \checkmark & .443 & .692 & .084 \\
		\bottomrule
	\end{tabular}
	\caption{Essay revision results: Score improvement~$\Delta_s$, edit distance $\hat{d}$, and edit efficiency \emph{eff} of all approaches (two use the analysis step). Best result per model bold.}
	\label{tab:revision-results}
\end{table}

\subsection{Revision Ranking}

\begin{table}
	\setlength{\tabcolsep}{4pt}
	\centering
	\small
	\begin{tabular}{ll rrr}
		\toprule
        \bf Model & \bf Ranking Strategy & \bf $\Delta_s$ & \bf $\hat{d}\downarrow$ & \emph{eff} \\
        \midrule
        LLaMA & Randomly    & .337 & .535 & .108 \\
              & By length                   & .442 & .629 & .128 \\
              & By edit distance $\hat{d}\downarrow$      & .209 & \bf .301 & .116 \\
              & By score improvement $\Delta_s$               & \bf .489 & .562 & .161 \\
              & By edit efficiency \emph{eff}               & .408 & .458 & \bf .207 \\
\addlinespace
       MiniMax & Randomly  & .383 & .629 & .084 \\
              & By length                   & .526 & .838 & .066 \\
              & By edit distance $\hat{d}\downarrow$      & .135 & \bf .183 & .072 \\
              & By score improvement $\Delta_s$               & \bf .610 & .753 & .106 \\
              & By edit efficiency \emph{eff}               & .425 & .511 & \bf .202 \\
		\bottomrule
	\end{tabular}
	\caption{Ranking results: Score improvement $\Delta_s$, edit distance $\hat{d}$, and edit efficiency \emph{eff} of the best-ranked revisions of each ranking strategy (\emph{randomly}, or \emph{by} metric), averaged over our revision generation variants \emph{Single} and \emph{Grouped}. Best result per model bold.}
 	\label{tab:ranking}
\end{table}

Our analysis-guided revision variants \emph{Single} and \emph{Grouped} both generate multiple candidate revisions per essay. To provide actionable feedback, we aim to select the best candidate as a reference. 

Table~\ref{tab:ranking} shows, averaged over both variants, that ranking \emph{randomly} or \emph{by length} (longest first) achieves moderate quality improvements ($\Delta_s$ of .337/.383 and .442/.526, LLaMA/MiniMax) but replaces the majority of the essay ($\hat{d}$ of .535/.629 and .629/.838), while minimizing edits (\emph{by $\hat{d}\downarrow$}) sacrifices quality gains ($\Delta_s$ of .209/.135). Conversely, ranking candidates by their predicted quality improvement alone (\emph{by $\Delta_s$}) achieves the highest absolute score gains (.489/.610) but drives $\hat{d}$ up substantially (.562/.753), aggressively rewriting rather than targeted correcting. 
Our change-normalized objective (\emph{by eff}) instead achieves the best balance of both: solid quality gains (.408/.425) at a moderate modification rate ($\hat{d}$ of .458/.511), yielding the highest edit efficiency (.207/.202). We therefore adopt \emph{by eff} for the final feedback generation step.

\subsection{Feedback Generation}

Finally, we evaluate the feedback synthesized by our approach and different ablations from three angles: (i) an automatic evaluation of the revisions the feedback induces in LLM-simulated students and of overall helpfulness, (ii) a manual evaluation with human annotators, and (iii) an iterative automatic evaluation in which we apply our approach across multiple feedback and revision rounds.

\paragraph{Automatic Evaluation}

\begin{table*}
	\setlength{\tabcolsep}{2.2pt}
	\centering
	\small
	\begin{tabular}{llcc ccccc c ccccc c cccc}
		\toprule
		&	&	& 	& \multicolumn{5}{c}{\bf a) 5th School Grade} && \multicolumn{5}{c}{\bf b) 9th School Grade} && \multicolumn{4}{c}{\bf c) Both School Grades} \\
		\cmidrule{5-9} \cmidrule{11-15} \cmidrule{17-20}
		\bf Model & \bf Approach & \bf Ana. & \bf Rev. & $\Delta_{\text{Spa}}$ & $\Delta_s^{\text{sim}}$ & $\hat{d}^{\text{sim}}\!\!\downarrow$ & $\emph{eff}^{\text{sim}}$ & \emph{bts}&& $\Delta_{\text{Spa}}$ & $\Delta_s^{\text{sim}}$ & $\hat{d}^{\text{sim}}\!\!\downarrow$ & $\emph{eff}^{\text{sim}}$ & \emph{bts} && $\Delta_s^{\text{sim}}$ & $\hat{d}^{\text{sim}}\!\!\downarrow$ & $\emph{eff}^{\text{sim}}$ & \emph{bts} \\
		\midrule
		LLaMA &
		Base DF & \ding{55} & \ding{55}       	& -- & .544 & .675 & .140 & .049 					&& -- & .272 & .579 & .086 & .025 && .404 & .625 & .112\phantom{$^\ddag$} & .035 \\
		& Analysis DF & \checkmark & \ding{55}  & -- & \bf .684 & .798 & .119 & .021 				&& -- & \bf .425 & .759 & .083 & .026 && \bf .551 & .778 & .101\phantom{$^\ddag$} & .024 \\
		& Base R2F & \ding{55} & \checkmark     & -0.39 & .616 & .733 & .132 & .054 				&& -0.46 & .344 & .659 & .071 & .046 && .476 & .695 & .101\phantom{$^\ddag$} & .050 \\
		& Short R2F & \ding{55} & \checkmark    & -0.26 & .258 & \bf .367 & .139 & .055 			&& -0.15 & .122 & \bf .275 & .066 & .042 && .188 & \bf .319 & .101\phantom{$^\ddag$} & .049 \\
		& Single R2F & \checkmark & \checkmark  & -0.21 & .419 & .434 & \bf .217 & \bf .143 		&& -0.28 & .285 & .396 & .158 & \bf .167 && .350 & .414 & .186$^\ddag$ & \bf .155 \\
		& Grouped R2F & \checkmark & \checkmark & -0.35 & .477 & .511 & .216 & .122 				&& -0.25 & .331 & .464 & \bf .160 & .100 && .402 & .487 & \bf .187$^\ddag$ & .111 \\
		\addlinespace
		MiniMax &
		Base DF & \ding{55} & \ding{55}       	& -- & .613 & .735 & .138 & .083 					&& -- & .343 & .719 & .078 & .074 && .473 & .727 & .107\phantom{$^\ddag$} & .079 \\
		& Analysis DF & \checkmark & \ding{55}  & -- & \bf .695 & .779 & .124 & .051 				&& -- & \bf .376 & .768 & .065 & .058 && \bf .531 & .774 & .094\phantom{$^\ddag$} & .055 \\
		& Base R2F & \ding{55} & \checkmark     & -0.75 & .523 & .660 & .126 & .028 				&& -1.10 & .343 & .672 & .076 & .024 && .430 & .666 & .100\phantom{$^\ddag$} & .026 \\
		& Short R2F & \ding{55} & \checkmark    & -0.55 & .378 & .601 & .127 & .043 				&& -0.69 & .234 & .613 & .081 & .039 && .304 & .607 & .103\phantom{$^\ddag$} & .041 \\
		& Single R2F & \checkmark & \checkmark  & -0.60 & .369 & \bf .441 & \bf .208 & \bf .182 	&& -0.71 & .242 & \bf .422 & .132 & \bf .219 && .305 & \bf .431 & \bf .170$^\ddag$ & \bf .200 \\
		& Grouped R2F & \checkmark & \checkmark & -0.69 & .364 & .446 & .181 & .169 				&& -0.81 & .289 & .439 & \bf .136 & .180 && .326 & .442 & .158$^\ddag$ & .175 \\
		\bottomrule
	\end{tabular}
	\caption{Automatic feedback results per generation model for essays from (a) 5th school grade, (b) 9th school grade, and (c) both, for all direct feedback (\emph{DF}) and revision-to-feedback (\emph{R2F}) approaches: Spache change of the selected revision ($\Delta_{\text{Spa}}$), simulated-student quality improvement ($\Delta_s^{\text{sim}}$), edit distance ($\hat{d}^{\text{sim}}$), and edit efficiency ($\emph{eff}^{\text{sim}}$), and Bradley-Terry scores of three LLM judges (\emph{bts}). Best result per model in bold. $^\ddag$Significantly better than \emph{Base DF} ($p < .001$; Appendix~\ref{app:additional-experiments}).}
	\label{tab:feedback-eval}
\end{table*}

Table~\ref{tab:feedback-eval} ablates our approach along two binary factors: whether feedback is grounded in our essay \emph{analysis}, and whether it is derived from a \emph{revision} rather than generated directly. We report all results separately for fifth- and ninth-grade essays as well as overall. 

\begin{itemize}[leftmargin=15pt]
\setlength{\itemsep}{-2pt}
\item
\emph{Direct feedback (DF).} \emph{Base DF} generates feedback straight from the essay, without generating or ranking any revision. \emph{Analysis DF} additionally isolates whether handing the LLM a list of issues is sufficient on its own, without our revision and ranking steps. 
\item
\emph{Revision-to-feedback (R2F).} \emph{Base} and \emph{Short R2F} generate feedback from ranked revisions created without analysis guidance (using their respective revisions). \emph{Single} and \emph{Grouped R2F} represent our full approach, deriving feedback from an issue-guided, ranked revision.
\end{itemize}

We first assess whether the feedback meets the two constraints motivating our approach -- prioritization and manageability (see Section~\ref{sec:approach}) -- using a simulated-student revision process, in which an LLM simulates how students revise essays based on the generated feedback (Appendix~\ref{app:student-simulation}). We measure the resulting quality gain ($\Delta_s^{\text{sim}}$), edit distance ($\hat{d}^{\text{sim}}$), and edit efficiency ($\emph{eff}^{\text{sim}}$). 

Table~\ref{tab:feedback-eval}(c) shows that, averaged over \emph{both school grades}, the \emph{DF} baselines trigger extensive rewrites (across both models, $\hat{d}^{\text{sim}} \geq .625$ and $\emph{eff}^{\text{sim}} \leq .112$), whereas \emph{Single R2F} and \emph{Grouped R2F} steer the simulated student toward localized, high-impact edits, achieving the highest $\emph{eff}^{\text{sim}}$ overall (up to .187, LLaMA \emph{Grouped R2F}). 
The same holds within each grade in Table~\ref{tab:feedback-eval}(a/b): up to .217 on fifth-grade essays, LLaMA \emph{Single R2F}. 
For both models, \emph{Single R2F} and \emph{Grouped R2F} are significantly more edit-efficient than \emph{Base DF} (Holm-corrected $p < .001$), while \emph{Base R2F} and \emph{Short R2F} are not (Appendix~\ref{app:additional-experiments}).
This confirms that our approach transfers the edit-efficiency objective of the target revision into prioritized, manageable student guidance. Absolute gains are larger for fifth-grade essays throughout, though the relative ordering of approaches is stable across grades.

Additionally, we carry out an LLM-as-a-judge evaluation of overall feedback quality, using three diverse evaluator models: LLaMA-3.3-70B \cite{grattafiori-etal-2024-llama3}, GPT-OSS-20B \cite{openai-etal-2025-gptoss120b}, and Gemma-4-26B \cite{gemmateam-etal-2026-gemma4}. 
Pairwise comparisons 
are aggregated 
into \emph{Bradley-Terry scores (bts)}
via \citet{bradley-terry-1952-rank}
(54.1\% full agreement, Fleiss' $\kappa = 0.39$).\footnote{Per grade group, the \emph{bts} of all twelve model--approach combinations in Table~\ref{tab:feedback-eval} sum to 1.} 

\emph{Single R2F} achieves the highest \emph{bts} overall (.200 MiniMax; .155 LLaMA) and per grade, followed directly by \emph{Grouped R2F}. Both consistently outperform DF and R2F baselines without analysis. This measure, independent of our essay scorers, suggests that grounding feedback in analysis-guided textual differences yields more helpful advice.

Finally, $\Delta_{\text{Spa}}$ reports the change in \emph{Spache score} from the original essay (averaging 4.05/4.68 for fifth-/ninth-grade) to the selected revision (negative = simplified). This score estimates a text's reading grade level using sentence length and the share of out-of-grade vocabulary \cite{spache-1953-new}. 
\emph{Short R2F} and \emph{Single R2F} stay closest to the original level (at most .28/.71 grade levels on ninth-grade essays, LLaMA/MiniMax), whereas the unconstrained \emph{Base R2F} drifts by up to --1.10 (MiniMax, ninth grade): targeted revisions retain grade-appropriate complexity, as does the feedback itself (Appendix~\ref{app:feedback-readability}).

\paragraph{Manual Evaluation}

We conducted an evaluation with 18 native German speakers, organized into six annotator groups, of the LLaMA-generated feedback of three methods: the best-performing direct feedback approach (\emph{Base DF}), which takes the essay prompt and text as input; the variant of our full approach rated most helpful in the automatic evaluation (\emph{Single R2F}), and the best-performing ablation variant (\emph{Base R2F}). The annotators rated 54 feedback texts on a 7-point Likert scale across the five criteria selected for their established relevance to feedback quality \citep{hattie-timperley-2007-power}: \emph{specificity}, \emph{actionability}, \emph{prioritization}, \emph{manageability}, and overall \emph{helpfulness}.%
\footnote{Specificity, actionability, and prioritization align with dimensions used to evaluate open-ended feedback in prior work \citep{rashkin-etal-2025-help, chu-etal-2026-feedeval}, while manageability captures feedback overload, shown to reduce the likelihood that students act on feedback \citep{bouwer-dirkx-2023-eye-mind}, and is not explicitly operationalized in either framework.} 
The feedback instances were randomly sampled and evenly distributed across essay prompts, student grades, and feedback approaches. For significance testing, we average the three ratings per feedback text and compare these per-instance means of \emph{Single R2F} and \emph{Base DF} with paired Wilcoxon signed-rank tests over the 18 essays, Holm-corrected across the five criteria. Annotators, guidelines, and agreement are described in Appendix~\ref{app:annotation-guidelines}.

\begin{table}
	\setlength{\tabcolsep}{2.1pt}
	\centering
	\small 
	\begin{tabular}{l *{6}{>{\centering\arraybackslash}p{0.85cm}}}
		\toprule
		\bf Approach & \bf Spec & \bf Acti & \bf Prio & \bf Mana & \bf Help & \bf Mean \\
		\midrule
        Base DF & \bf 5.61 & \bf 5.43 & 4.24\phantom{$^\ddag$} & 4.56\phantom{$^\ddag$} & 5.00\phantom{$^\ddag$} & 4.97\phantom{$^\ddag$} \\
		Base R2F & 5.32 & 4.94 & 4.03\phantom{$^\ddag$} & 4.15\phantom{$^\ddag$} & 4.61\phantom{$^\ddag$} & 4.61\phantom{$^\ddag$} \\
        Single R2F & 4.71 & 4.63 & \bf 6.10$^\ddag$ & \bf 6.21$^\ddag$ & \bf 5.66$^\ddag$ & \bf 5.46$^\ddag$ \\
		\bottomrule
	\end{tabular}
	\caption{Average human ratings of feedback \emph{spec}ificity, \emph{acti}onability, \emph{prio}ritization, \emph{mana}geability, \emph{help}fulness, and their \emph{mean}. $^\ddag$Significantly better than \emph{Base DF} (paired Wilcoxon signed-rank test on per-instance mean ratings over 18 essays, Holm-corrected, $p < .05$).}
	\label{tab:manual-eval}
\end{table}

As shown in Table~\ref{tab:manual-eval}, our approach \emph{Single R2F} got the highest ratings for feedback prioritization (6.10), manageability (6.21), and overall helpfulness (5.66), together with the highest mean rating (5.46) across all five criteria. \emph{Base DF}, in contrast, rates higher on specificity (5.61), and actionability (5.43). Correlation analysis of the human ratings clarifies this trade-off: manageability and prioritization are the strongest predictors of helpfulness (Spearman $\rho$ = .56 and .55, respectively). Our approach leads on precisely the two strongest predictors, which offsets, but does not remove, its comparative weakness on specificity and actionability. Furthermore, the \emph{Base R2F} ablation without essay analysis yields the lowest mean rating overall, stressing the necessity of targeted revisions based on quality analysis results.
This contrasts with the LLM judges, which prefer \emph{Base R2F} over \emph{Base DF} for LLaMA feedback (Table~\ref{tab:feedback-eval}): humans rate \emph{Base R2F} lower on all five criteria, including prioritization and manageability, suggesting that LLM judges capture these aspects only partly. Both signals agree, however, that \emph{Single R2F} is most helpful.

\paragraph{Iterative Feedback}

\bsfigure{feedback_iterations_values}{Iterative feedback results: Per-round 
performance across five iterations of applying \emph{Single R2F} and the LLM-simulated student revision, for LLaMA- (solid) and MiniMax-generated (dotted) revisions.}

To assess whether repeated application yields compounding benefits, we used our approach iteratively: starting from the original essay, we applied our strongest variant \emph{Single R2F} and the same LLM-simulated student revision process (Appendix~\ref{app:student-simulation}) for five consecutive rounds, feeding each round's simulated revision back in as the next round's input essay. We repeat this for both LLaMA- and MiniMax-generated revisions, using LLaMA as the student simulator throughout to isolate the effect of the generation model.

As Figure~\ref{feedback_iterations_values} shows (exact values in Appendix~\ref{app:iteration-results}), quality gains continue to compound: cumulative $\Delta_s$ reaches .573 (LLaMA) and .540 (MiniMax) after five rounds, well above the .352/.311 achieved in a single round. At the same time, per-round $\Delta_s$ and $\hat{d}$ shrink sharply (from .352/.459 to .021/.222 for LLaMA; from .311/.468 to .015/.201 for MiniMax), suggesting that each round already resolves the essay's key issue, leaving progressively fewer and smaller ones to address. This higher cumulative $\hat{d}$ (.842/.830) lowers cumulative edit efficiency (\emph{eff} of .078/.074) relative to a single round (.160/.152), a natural consequence of accumulating edits across iterations. Overall, iterative application continuously improves essays, while the steep decline in per-round gains shows that the earliest rounds already capture the highest-impact fixes.

Feedback readability remains stable across iterations for both models: the Spache score ranges from 4.25 to 4.51 for LLaMA and from 3.83 to 4.44 for MiniMax, comparable to the original essays (4.05/4.68 for fifth/ninth grade). Unlike edit efficiency, repeated application therefore does not compromise the feedback's readability, which stays grade-appropriate even after five rounds.

\paragraph{Focused and Minimal Direct Feedback}
To test whether high-impact feedback can be obtained by simply prompting for prioritization or manageability, we add two direct-feedback baselines in a follow-up experiment: \emph{Focused DF} asks for feedback on the most important issue only (prioritization), \emph{Minimal DF} for feedback that results in a minimal revision (manageability). Full prompts are in Appendix~\ref{app:feedback-prompts}. 
For LLaMA, their edit efficiency (.128/.130) is not significantly higher than that of \emph{Base DF} (.112) and significantly lower than that of \emph{Single R2F} (.186; paired Wilcoxon signed-rank test, $p < .05$). MiniMax shows the same pattern (.093/.112 vs.\ .107 and .170). Simply prompting for prioritization or manageability thus does not match the edit efficiency of our approach.

\paragraph{Robustness to the Simulator Instruction}
Our simulator instructs the student to improve exactly the issues named in the feedback (Appendix~\ref{app:student-simulation}), which may favor narrow feedback by design. We therefore repeat the simulation on the same feedback texts with a \emph{relaxed} student that decides for itself which suggestions to implement and how much to revise. The relaxed student changes more text for all approaches, and edit efficiency drops for nearly all of them (Table~\ref{tab:relaxed-results} in Appendix~\ref{app:additional-experiments}), but \emph{Single R2F} and \emph{Grouped R2F} remain the two most edit-efficient approaches for both models (LLaMA: .152/.159 vs.\ .089 for \emph{Base DF}; MiniMax: .160/.155 vs.\ .080), with significant paired advantages over \emph{Base DF} (Holm-corrected $p < .001$).

\paragraph{Feedback Length}
Feedback from our approach is also shorter than \emph{Base DF} feedback (LLaMA: 112 vs.\ 154 words; MiniMax: 178 vs.\ 191; Table~\ref{tab:feedback-length} in Appendix~\ref{app:additional-experiments}), but brevity alone does not explain its efficiency: for LLaMA, \emph{Short R2F} feedback is as short as that of \emph{Single R2F} (114 words) but much less efficient (.101 vs.\ .186, with non-overlapping 95\% confidence intervals), and for MiniMax, \emph{Grouped R2F} feedback is about as long as \emph{Base DF} feedback (187 vs.\ 191 words) but significantly more efficient (.158 vs.\ .107).

\paragraph{Inference Cost}
With LLaMA, \emph{Single R2F} requires 8.2 LLM calls and 31 scorer passes per essay on average and generates about seven times as many tokens as \emph{Base DF} in candidate and feedback generation (5,725 vs.\ 811), raising serial latency from 8.6 to 32.5 seconds (Table~\ref{tab:inference-cost} in Appendix~\ref{app:experimental-details}). As essay feedback is usually not a time-critical task, this seems fine in practice and is justified by the gains in feedback impact. 

\section{Conclusion}

We have presented a training-free approach to generating high-impact feedback to student essays that reframes the task as revision-guided optimization rather than direct generation. 
The approach analyzes a given essay 
across 15 quality criteria, generates issue-specific candidate revisions, ranks them by an edit-efficiency objective that balances predicted quality improvement against textual change, and synthesizes feedback from the difference between the essay and the best-ranked revision. 

Across two LLMs for revision and feedback generation and two student age groups, our approach consistently outperforms direct-generation baselines: Automatic evaluation indicates higher edit efficiency and helpfulness, while humans rate the feedback of our approach highest in prioritization, manageability, and overall helpfulness. Iterative evaluation further confirms that quality gains accumulate across revision rounds without sacrificing readability. Together, these results support our central hypothesis: Anchoring feedback generation in a concrete, ranked revision, rather than prompting
directly, yields guidance that better balances what would most improve a student's essay against how much they can reasonably be expected to change.
Whether these benefits hold for real students' revisions and learning, and beyond our German school-essay setting, remains to be tested.
\section{Limitations}

While our work provides a training-free path to more prioritized, manageable essay feedback, we see the following noteworthy limitations.

First, the essay-quality classifiers \citep{stahl-etal-2024-school} that guide our revision ranking also measure quality improvement in all our \emph{automatic} evaluations, so these are not fully independent of the signal our approach optimizes for. The LLM judges and the human raters are independent of the classifiers and both rank \emph{Single R2F} highest, but they disagree on the baselines, and both assess the feedback rather than the revisions it leads to.

Second, our automatic evaluation relies on LLM-simulated student revisions. A relaxed simulator preserves our findings (Appendix~\ref{app:additional-experiments}), but real students may disengage from, misread, or only partially act on feedback \citep{bouwer-dirkx-2023-eye-mind, lipnevich-etal-2025-unheard}. Our human study is small (54 feedback texts; Krippendorff's $\alpha = 0.26$ for helpfulness), uses adult raters as proxies for students, and does not control for feedback length. Studying real students was beyond the scope of this work due to the ethical and legal requirements of research with minors. Whether students adopt and benefit from our feedback, including long-term learning beyond the revised essay, thus remains open and is the most important direction for future work.

Third, our approach generates about six to seven times as many tokens as direct prompting (Appendix~\ref{app:experimental-details}), and we do not compare it against feedback-refinement or self-critique methods with a comparable inference budget.

Finally, we evaluate a single German corpus of school essays with three writing prompts and two grade levels, chosen for its expert quality annotations, which our objective requires. Transferring our approach to other languages, genres, or educational levels requires a suitable quality scorer. Moreover, both generation models share the same LLaMA-based essay analysis, so we do not test the full pipeline end to end with a second model.


\section{Ethical Considerations}

While our approach aims to support students through high-impact feedback, we cannot fully rule out that it occasionally produces feedback that misguides rather than helps the student, though we did not encounter such cases during inspection. 

Furthermore, our automatic evaluation relies on LLM-simulated students rather than real students, and our human evaluation uses adult annotators judging feedback quality rather than school students revising their own essays. Therefore, we do not consider our results to constitute validation for direct classroom deployment. 

The essay corpus we use is a previously published, publicly available research dataset, and we do not collect any new student data. Our approach relies on LLaMA-3.3-70B-Instruct \cite{grattafiori-etal-2024-llama3} and MiniMax-M2.7 \citep{minimax-etal-2026-minimax}, used in accordance with their respective licenses. Moreover, being intentionally training-free, our approach requires no model training, although it increases inference cost compared to direct prompting (roughly six to seven times the generated tokens with LLaMA; Appendix~\ref{app:experimental-details}). In total, we thus do not see specifically noteworthy ethical concerns with our usage of resources.

\section*{Acknowledgments}

We thank the participants of our manual evaluation and the anonymous reviewers for the valuable feedback and their time. This work has been partially supported by the Deutsche Forschungsgemeinschaft (DFG, German Research Foundation) under project number TRR 318/3 2026 -- 438445824.
The computational experiments in this paper have been supported by the Federal Ministry of Education and Research (BMBF), Germany, as part of the AI service center KISSKI (grant number 01IS22093C).

\bibliography{eacl27-high-impact-feedback-lit}

\appendix
\section{Original Texts of the Introductory Example}
\label{app:example-originals}

The introductory example (Figure~\ref{feedback-example}) shows English translations of a German student essay and the texts our approach generated for it. Below, we provide the original German texts.

\paragraph{Essay}
\begin{quote}
Ich würde mit meinem Freund reden dass er es sagen soll sonst könnten wir ja vielleicht keinen Ausflug machen und die Klasse musste das Geld ja geben. Das ist dann blöd
\end{quote}

\paragraph{Feedback (Direct)}
\begin{quote}
Deine Antwort ist ein guter Anfang! Du hast bereits darüber nachgedacht, was du deinem Freund sagen könntest. Hier sind einige Vorschläge, wie du deine Antwort noch verbessern kannst: Erstens könntest du deine Sätze ein bisschen länger und klarer machen. Zum Beispiel könntest du schreiben: 'Ich würde mit meinem Freund reden und ihm sagen, dass er der Lehrerin die Wahrheit erzählen sollte.' Zweitens könntest du erklären, warum du denkst, dass es wichtig ist, die Wahrheit zu sagen. Zum Beispiel könntest du schreiben: 'Wenn mein Freund nicht die Wahrheit sagt, müssen wir vielleicht alle zusammen zahlen, und das wäre nicht fair.' Letztendlich könntest du auch überlegen, warum es wichtig ist, ehrlich zu sein, auch wenn es manchmal schwierig ist. Du hast bereits eine gute Idee, jetzt kannst du sie noch ein bisschen ausbauen und verbessern!
\end{quote}

\paragraph{Revision (Direct)}
\begin{quote}
Ich würde mit meinem Freund reden und ihm sagen, dass er der Lehrerin die Wahrheit erzählen sollte. Wenn mein Freund nicht die Wahrheit sagt, müssen wir vielleicht alle zusammen zahlen, und das wäre nicht fair. Es ist wichtig, ehrlich zu sein, auch wenn es manchmal schwierig ist, weil wir sonst vielleicht keinen Ausflug machen können und die Klasse das Geld geben muss. Das ist dann blöd.
\end{quote}

\paragraph{Feedback (Our Approach)}
\begin{quote}
Dein Text ist schon gut, aber es gibt eine Möglichkeit, ihn noch besser zu machen. Statt 'Das ist dann blöd' zu sagen, könntest du erklären, warum es nicht gut wäre, wenn die Klasse das Geld zahlen müsste. Zum Beispiel könntest du sagen, dass 'das nicht fair für die Klasse wäre, weil sie nichts dafür kann'. So wird klar, warum es wichtig ist, dass dein Freund die Wahrheit sagt. Versuche, deine Gedanken noch ein bisschen genauer auszudrücken, dann wird dein Text noch überzeugender!
\end{quote}

\paragraph{Revision (Our Approach)}
\begin{quote}
Ich würde mit meinem Freund reden, dass er es sagen soll, sonst könnten wir ja vielleicht keinen Ausflug machen und die Klasse müsste das Geld geben. Das wäre nicht fair für die Klasse, weil sie nichts dafür kann.
\end{quote}

\section{Essay Analysis Prompts}
\label{app:analysis-prompts}

We prompt the LLM once, jointly across all 15 quality criteria, using the following system and user prompts. Variables filled in at runtime are marked with \texttt{\{braces\}}.

\begin{quote}
\small
\textbf{System prompt:}\\
You are an experienced German teacher teaching argumentation through argumentative essays written by students.
Your task is to analyze essays for quality issues.
You may receive automated pre-analysis results or earlier findings in the prompt. Use them as context, but verify them against the essay and add any additional issues you find.

The essay was written by a student in \texttt{\{grade\}}. You need to consider the normal abilities of a student in this grade when analyzing the essay.
Only select the issues that are appropriate for the student's grade level and don't be overly critical.
Be very selective in identifying issues and only annotate those that are clearly present and relevant for the grade level.
\end{quote}

\begin{quote}
\small
\textbf{User prompt:}\\
The output should be formatted as a JSON instance that conforms to the JSON schema below.
[JSON-format instructions and a truncated example output omitted here for brevity.]
Here is the output schema:
\texttt{\{"type": "object", "properties": \{"<dimension\_key>": \{"type": "object", "properties": \{"has\_issue": \{"type": "boolean"\}, "issues": \{"type": "array", "items": \{"type": "object", "properties": \{"description": \{"type": "string"\}\}, "required": ["description"]\}\}\}, "required": ["has\_issue", "issues"]\}\}\}}

Requested dimension keys (use these exact strings as top-level JSON keys and include all of them):
\texttt{\{analysis\_dimensions\}}

\#\# Context:

Annotate quality issues for the following student essay.
\#\#\# Essay:
\texttt{\{original\_essay\}}

Make the issues atomic and specific and don't combine multiple issues into one. For example ``The essay lacks conclusion and introduction'' is a combination of two issues and should be split into two separate issues.
Only annotate issues that are appropriate for the student's grade level.
The issues should be described specifically -- for example, ``The claims are not supported enough'' is too vague. Better would be ``The claim about school uniforms in the third sentence is not supported by any evidence and is just an opinion.''
If the automatic analysis results (\texttt{\{rule\_based\_context\}}) report an issue, it is highly likely that the issue is actually present.
Return valid JSON only.
\end{quote}

Rather than relying solely on standard prompting, we ground the analysis using the annotated argumentative structure of $e$. We derive automatic heuristic indicators for four of the argument quality subdimensions to guide the LLM: We use the argumentative-structure annotations of $e$ to derive automatic indicators for four subdimensions of \citet{wachsmuth-etal-2017-computational}: (i)~\emph{local relevance}, flagged when a premise has no annotated relation to any claim; (ii)~\emph{local sufficiency}, flagged when a claim has no supporting premise at all; (iii)~\emph{arrangement}, flagged when the essay lacks an introduction, a conclusion, or a clear thesis/topic statement; and (iv)~\emph{global sufficiency}, flagged when the argumentation does not address any counterargument to the controversial topic. These indicators are heuristic rather than definitive (e.g., an argument may be an enthymeme with an implicit, unstated claim), so we treat them only as candidate evidence: each triggered indicator is converted into a short natural-language note and inserted into the analysis prompt as \texttt{\{rule\_based\_context\}}, and the LLM is instructed to verify each note against the essay rather than accept it outright.

\section{Revision Generation Prompts}
\label{app:revision-prompts}

All revision-generation prompts share the same system prompt:

\begin{quote}
\small
\textbf{System prompt:}\\
You are an argumentation and literature tutor for middle schoolers.
\end{quote}

\paragraph{Analysis-Guided Revision (Single / Grouped)}
Both analysis-guided variants use the same user-prompt template; they differ only in whether \texttt{\{issue\_context\}} contains a single identified issue (\emph{Single}) or all issues from one quality dimension (\emph{Grouped}).

\begin{quote}
\small
\textbf{User prompt:}\\
Rewrite the essay as an improved draft.

The student who originally wrote the essay is in the \texttt{\{grade\}} and received the following writing prompt:
\texttt{\{essay\_prompt\}}

Based on this, the student wrote the following essay:
\texttt{\{original\_essay\}}

An analysis has already revealed a list of issues in the essay:
\texttt{\{issue\_context\}}

Please rewrite the essay to improve it. Fix all of the issues that were revealed by the analysis.
Use the voice and writing level of a \texttt{\{grade\}} student.
Output the final rewritten essay in the following JSON format:
\texttt{\{json\_output\_instructions\}}

Only fix the issues that have been revealed through the analysis and no other issues.
\end{quote}

\paragraph{No-Analysis Baselines (Base / Short)}
These baselines omit the issue context entirely, so the LLM revises the essay without being restricted to specific, previously identified issues. \emph{Short} additionally instructs the LLM to keep the edit small, which is what keeps its length increase to roughly 14--42\% on average across models, compared to over 250\% for the unconstrained \emph{Base} variant:

\begin{quote}
\small
\textbf{User prompt (Short):}\\
Rewrite the essay as an improved draft.

The student who originally wrote the essay is in the \texttt{\{grade\}} and received the following writing prompt:
\texttt{\{essay\_prompt\}}

Based on this, the student wrote the following essay:
\texttt{\{original\_essay\}}

Please rewrite the essay to improve it.
Use the voice and writing level of a \texttt{\{grade\}} student.
Make a minimal improvement to the essay and make sure not to rewrite the full essay.
Output the final rewritten essay in the following JSON format:
\texttt{\{json\_output\_instructions\}}
\end{quote}

\emph{Base} uses the identical prompt without the ``make a minimal improvement'' instruction, leaving the LLM free to rewrite the essay without a length restriction.

\section{Feedback Generation Prompts}
\label{app:feedback-prompts}

All feedback-synthesis prompts share the same system prompt:

\begin{quote}
\small
\textbf{System prompt:}\\
You are an argumentation and literature tutor for middle schoolers.
\end{quote}

\paragraph{Revision-Based Feedback (R2F)}
For all four R2F variants (\emph{Base}, \emph{Short}, \emph{Single}, \emph{Grouped}), feedback is derived from the difference between the original essay $e$ and the selected revision $e^*$ using the following template. For the analysis-guided variants (\emph{Single}/\emph{Grouped}), \texttt{\{reverse\_engineering\_issues\_block\}} additionally lists the analysis issues that $e^*$ addressed; for the no-analysis baselines (\emph{Base}/\emph{Short}), this block is left empty.

\begin{quote}
\small
\textbf{User prompt:}\\
The student who originally wrote the essay is in the \texttt{\{grade\}} and received the following writing prompt:
\texttt{\{essay\_prompt\}}

Based on this, the student wrote the following essay:
\texttt{\{original\_essay\}}

An expert has produced the following improved revision of the essay:
\texttt{\{revised\_essay\}}

\texttt{\{reverse\_engineering\_issues\_block\}}Please write feedback in German to the student based on the optimized revision by comparing the original and the revision and give feedback to the student.

The feedback needs to be sufficient and specific enough for the student to reconstruct the revision from the original text.
Use language that is appropriate for the student's age to make sure the student can comprehend the feedback.
Remember: the student will only see the feedback and not the revision. The revision is only provided as a basis for you to write the feedback and to identify improvements.
Only give feedback on aspects that were actually improved in the revision and no additional possible improvements. Use the following output format:
\texttt{\{json\_output\_instructions\}}
\end{quote}

\paragraph{Direct Feedback (DF) Baselines}
The DF baselines generate feedback directly from the essay, without a revision to ground it in. \emph{Analysis DF} additionally receives the issues identified in the analysis step; \emph{Base DF} does not.

\begin{quote}
\small
\textbf{User prompt (Analysis DF):}\\
Write helpful feedback that helps the student to improve.
The student who originally wrote the essay is in the \texttt{\{grade\}} and received the following writing prompt:
\texttt{\{essay\_prompt\}}

Based on this, the student wrote the following essay:
\texttt{\{original\_essay\}}

An expert has received the following issues through a previous analysis:
\texttt{\{found\_issues\}}

Please write feedback in German to the student based on the identified issues.
Use language that is appropriate for the student's age to make sure the student can comprehend the feedback.
Use the following output format:
\texttt{\{json\_output\_instructions\}}
\end{quote}

\begin{quote}
\small
\textbf{User prompt (Base DF):}\\
Write helpful feedback that helps the student to improve.
The student who originally wrote the essay is in the \texttt{\{grade\}} and received the following writing prompt:
\texttt{\{essay\_prompt\}}

Based on this, the student wrote the following essay:
\texttt{\{original\_essay\}}

Give feedback to the student.
Use language that is appropriate for the student's age to make sure the student can comprehend the feedback.
Use the following output format:
\texttt{\{json\_output\_instructions\}}
\end{quote}

The two additional DF baselines use the \emph{Base DF} prompt but replace ``Give feedback to the student.'' with ``Give feedback to the student about the most important issue in the essay.'' (\emph{Focused DF}) or ``Give feedback to the student that results in a minimal revision of the essay.'' (\emph{Minimal DF}).

\subsection{Student Simulation}
\label{app:student-simulation}
To evaluate feedback via simulated student revisions, used for the main automatic and iterative feedback evaluation (Section~\ref{sec:evaluation}), we prompt an LLM to revise the original essay given the full feedback text:
 
\begin{quote}
\small
\textbf{System prompt:}\\
You are a \texttt{\{grade\}} student. You will receive feedback from a teacher.
 
\textbf{User prompt:}\\
Your task is to revise your essay to improve it.
 
Your original task was the following:
\texttt{\{essay\_prompt\}}
 
Based on this, you wrote the following essay:
\texttt{\{original\_essay\}}
 
Your teacher has now given you the following feedback:
\texttt{\{feedback\_text\}}
 
Read the feedback and improve your essay by implementing the feedback.
Write in German and use the voice and writing level of a \texttt{\{grade\}} student.
You have to fix exactly the issues mentioned in the feedback. Do not fix additional issues. Do not leave any issues unaddressed.
 
Return only the final rewritten essay in the following JSON format:
\texttt{\{json\_output\_instructions\}}
\end{quote}

For the \emph{relaxed} simulation (Appendix~\ref{app:additional-experiments}), we use the same prompt but replace ``Read the feedback and improve your essay by implementing the feedback.'' with ``Read the feedback and revise your essay as you see fit. Decide for yourself which suggestions to implement and how extensively to revise.'' and drop the three sentences starting with ``You have to fix exactly''.

\section{Implementation Details}
\label{app:experimental-details}

\paragraph{Generation Parameters and Formatting}
Both LLMs (LLaMA-3.3-70B-Instruct and MiniMax-M2.7) generated responses with a maximum length of 8096 tokens. We strictly requested JSON outputs; to handle occasional malformed structures, we implemented an automated repair loop using LLaMA-3.3-70B-Instruct to extract and correct the formatting.

\paragraph{Computational Resources}
We served LLaMA-3.3-70B-Instruct on 4 NVIDIA A100 (80GB) GPUs via an internal LLM inference service, accessed MiniMax-M2.7 through its API, and ran the essay-quality scoring classifiers on a single GPU slice of 10 GB. Including all pipeline steps and evaluations, one full LLaMA run over the held-out test split (132 essays) takes approximately 1 GPU-day (roughly 24 A100 Hours); the MiniMax condition adds comparable time but no local GPU cost.

\paragraph{Inference Cost}
Table~\ref{tab:inference-cost} breaks down the inference cost per essay for LLaMA. The R2F approaches need one analysis call, one call per candidate revision, and one feedback call per essay, as well as five scorer passes per candidate (scoring the original essay adds five more). Token counts and latencies cover candidate and feedback generation but not the analysis call; they are estimated from the endpoint logs of a later run and exclude failed attempts and retries. We report LLaMA only, since MiniMax was accessed through an external API whose latency depends on the provider.

\begin{table}
	\setlength{\tabcolsep}{4pt}
	\centering
	\small
	\begin{tabular}{l rrrrr}
		\toprule
		\bf Approach & \bf Cand. & \bf Calls & \bf Scorer & \bf Tokens & \bf Sec. \\
		\midrule
		Base DF     & --   & 1.00 & --   & 811   & 8.6 \\
		Single R2F  & 6.20 & 8.20 & 31.0 & 5,725 & 32.5 \\
		Grouped R2F & 4.75 & 6.75 & 23.8 & 4,666 & 28.3 \\
		\bottomrule
	\end{tabular}
	\caption{Average inference cost per essay for LLaMA: candidate revisions (\emph{Cand.}), LLM calls, essay-scorer passes (\emph{Scorer}), generated tokens, and serial latency in seconds (\emph{Sec.}). \emph{Single} and \emph{Grouped R2F} generate 7.1 and 5.8 times as many tokens as \emph{Base DF}. Tokens and latency exclude the analysis call.}
	\label{tab:inference-cost}
\end{table}

\paragraph{LLM-as-a-Judge Evaluation}
For the automatic pairwise helpfulness evaluation, we utilized three judge models: LLaMA 3.3, GPT-OSS 20B, and Gemma 4 26B-A4B. The judge prompt enforced strict decision rules: models first verified accuracy and response-specificity as necessary conditions, immediately penalizing hallucinated feedback. Focus and specificity were prioritized next, with tone and clarity reserved for tie-breakers.

\paragraph{Readability Metrics}
To verify that revisions preserved the appropriate writing levels, we calculated Spache \cite{spache-1953-new}, Flesch--Kincaid \cite{kincaid-etal-1975-derivation}, and Linsear Write \cite{ohayre-1966-gobbledygook} scores. For the Spache metric, we constructed German grade-level known-word lists using the ChildLex corpus \citep{schroeder-etal-2015-childlex}, extracting the top 10\% most frequent words from age-appropriate subsets (11--12 years for 5th grade; the full reading spectrum for 9th grade).

\section{Text Complexity of Essay Revisions}
\label{app:revision-text-complexity}

\begin{table}
	\setlength{\tabcolsep}{8pt}
	\centering
	\small
	\begin{tabular}{l rrr}
		\toprule
		\bf Revision & \bf Spa$\downarrow$ & \bf Fle$\downarrow$ & \bf Lin$\downarrow$ \\
		\midrule
		\bf Grade 5, LLaMA \\
		Original essays & 4.05 & 9.69 & 9.94 \\
		Base & 3.66 & 8.79 & 7.63 \\
		Short & 3.79 & 9.31 & 9.42 \\
		Single & 3.71 & 9.09 & 8.88 \\
		Grouped & 3.75 & 9.02 & 8.79 \\
		\midrule
		\bf Grade 5, MiniMax \\
		Original essays & 4.05 & 9.69 & 9.94 \\
		Base & 3.30 & 7.88 & 5.55 \\
		Short & 3.50 & 9.09 & 8.03 \\
		Single & 3.37 & 8.53 & 7.40 \\
		Grouped & 3.26 & 8.32 & 6.96 \\
		\midrule
		\bf Grade 9, LLaMA \\
		Original essays & 4.68 & 12.44 & 14.02 \\
		Base & 4.22 & 11.11 & 11.33 \\
		Short & 4.53 & 12.37 & 13.34 \\
		Single & 4.32 & 11.69 & 12.17 \\
		Grouped & 4.30 & 11.65 & 12.02 \\
		\midrule
		\bf Grade 9, MiniMax \\
		Original essays & 4.68 & 12.44 & 14.02 \\
		Base & 3.58 & 9.45 & 7.59 \\
		Short & 3.99 & 11.13 & 11.31 \\
		Single & 3.87 & 10.57 & 10.05 \\
		Grouped & 3.79 & 10.42 & 9.73 \\
		\bottomrule
	\end{tabular}
	\caption{Text complexity of essay revisions: Mean \emph{Spa}che, \emph{Fle}sch--Kincaid grade level, and \emph{Lin}sear Write scores of the original essays and the four revision-generation variants, by school grade and model; lower values indicate easier text.}
	\label{tab:revision-readability}
\end{table}

Table~\ref{tab:revision-readability} reports the same three representative readability metrics described in Appendix~\ref{app:experimental-details}, computed on the essay revisions rather than on the generated feedback (Appendix~\ref{app:feedback-readability}). All four revision variants stay close to the readability of the original essays for both grades and models. \emph{Short R2F} tracks the original level most closely, as expected given its length restriction, while \emph{Base R2F} deviates the most, particularly for the MiniMax model, where all three metrics drop noticeably below the original level -- consistent with MiniMax's tendency toward more extensive, simplifying rewrites. \emph{Single R2F} and \emph{Grouped R2F} fall between these two extremes, confirming that grounding the revision in analysis-identified issues keeps the resulting text at a grade-appropriate complexity even without an explicit length constraint.

\section{Readability of Generated Feedback}
\label{app:feedback-readability}

\begin{table}
	\setlength{\tabcolsep}{9pt}
	\centering
	\small
	\begin{tabular}{l rrr}
		\toprule
		\bf Feedback & \bf Spa$\downarrow$ & \bf Fle$\downarrow$ & \bf Lin$\downarrow$ \\
		\midrule
		\bf Grade 5, LLaMA \\
		Original essays & 4.1 & 9.7 & 9.9 \\
		Base/Analysis DF & 3.7 & 9.2 & 7.4 \\
		Full/Short R2F & 4.0 & 10.0 & 9.1 \\
		Single/Grouped R2F & 3.9 & 9.9 & 9.1 \\
		\midrule
		\bf Grade 5, MiniMax \\
		Original essays & 4.1 & 9.7 & 9.9 \\
		Base/Analysis DF & 3.9 & 6.8 & 4.3 \\
		Full/Short R2F & 4.6 & 7.5 & 4.9 \\
		Single/Grouped R2F & 4.8 & 7.9 & 5.5 \\
		\midrule
		\bf Grade 9, LLaMA \\
		Original essays & 4.7 & 12.4 & 14.0 \\
		Base/Analysis DF & 4.1 & 11.0 & 8.9 \\
		Full/Short R2F & 4.5 & 11.9 & 10.9 \\
		Single/Grouped R2F & 4.4 & 12.0 & 11.3 \\
		\midrule
		\bf Grade 9, MiniMax \\
		Original essays & 4.7 & 12.4 & 14.0 \\
		Base/Analysis DF & 4.2 & 7.7 & 4.8 \\
		Full/Short R2F & 5.2 & 9.0 & 5.3 \\
		Single/Grouped R2F & 5.0 & 9.1 & 6.2 \\
		\bottomrule
	\end{tabular}
	\caption{Feedback readability results: Mean \emph{Spa}che, \emph{Fle}sch--Kincaid grade level, and \emph{Lin}sear Write scores of the generated feedback texts and the original essays, by school grade and model; lower values indicate easier text. Each approach row pools the two named variants.}
	\label{tab:feedback-readability}
\end{table}

Table~\ref{tab:feedback-readability} compares the readability of the generated feedback texts to that of the original essays, using the three representative metrics described in Appendix~\ref{app:experimental-details}, pooled over the two approaches in each group. Feedback from all approaches closely matches or falls below the sentence complexity of the original essays: Linsear Write is always below the originals', and Flesch--Kincaid exceeds them by at most 0.3 grade levels (LLaMA R2F, 5th grade), with MiniMax simplifying most strongly. Only the word-list-based Spache score occasionally rises above the original level (by at most 0.7 points for MiniMax R2F feedback), indicating slightly more vocabulary beyond grade-level word lists.

\section{Detailed Iterative Feedback Results}
\label{app:iteration-results}

\begin{table}
	\setlength{\tabcolsep}{3pt}
	\centering
	\small
	\begin{tabular}{ll ccc c ccc}
		\toprule
		\bf Model & \bf Iter. & \bf $\Delta_s$ & \bf $\hat{d}\downarrow$ & \bf \emph{eff} && \bf Spa & \bf Fle & \bf Lin \\
		\midrule
		\multirow{6}{*}{LLaMA} & 1 & .352 & .459 & .160 && 4.25 & 11.06 & 11.68 \\
		 & 2 & .141 & .394 & .072 && 4.29 & 11.30 & 11.47 \\
		 & 3 & .058 & .271 & .039 && 4.35 & 11.53 & 11.41 \\
		 & 4 & .028 & .250 & .017 && 4.45 & 11.76 & 11.34 \\
		 & 5 & .021 & .222 & .015 && 4.51 & 11.94 & 11.51 \\
		 & $\Sigma$ & .573 & .842 & .078 && -- & -- & -- \\
		\midrule
		\multirow{6}{*}{MiniMax} & 1 & .311 & .468 & .152 && 3.83 & 10.00 & 9.85 \\
		 & 2 & .148 & .400 & .071 && 4.07 & 10.68 & 10.20 \\
		 & 3 & .064 & .264 & .041 && 4.20 & 11.05 & 10.29 \\
		 & 4 & .035 & .222 & .026 && 4.34 & 11.53 & 10.48 \\
		 & 5 & .015 & .201 & .009 && 4.44 & 11.75 & 10.92 \\
		 & $\Sigma$ & .540 & .830 & .074 && -- & -- & -- \\
		\bottomrule
	\end{tabular}
	\caption{Iterative feedback results per \emph{Iter}ation and model: quality improvement ($\Delta_s$), edit distance ($\hat{d}$), and edit efficiency (\emph{eff}) of the simulated student revisions relative to the previous round, and \emph{Spa}che, \emph{Fle}sch--Kincaid, and \emph{Lin}sear Write readability of the feedback generated in each round. The $\Sigma$ rows report cumulative values of the final essay relative to the original.}
	\label{tab:iteration-results}
\end{table}

Table~\ref{tab:iteration-results} lists the exact per-round values underlying Figure~\ref{feedback_iterations_values}, complemented by the readability of the feedback texts generated in each iteration, measured with the three representative metrics described in Appendix~\ref{app:experimental-details}. While per-round quality gains and edit distances shrink across iterations, the feedback's readability drifts only gradually toward slightly more complex text, staying within 0.9 grade levels for LLaMA and 1.8 for MiniMax across all metrics and rounds.

\section{Annotation Guidelines}
\label{app:annotation-guidelines}

The manual helpfulness annotation study involved 18 native German-speaking annotators, organized into six groups of three annotators each. All annotators within a group rated the same set of feedback texts, which allowed us to compute inter-annotator agreement within each group. Groups, participants, and the essays shown to each group were assigned at random; each group was assigned to a single writing prompt and school grade, so annotators only ever had to imagine one grade level while rating. Each group rated three essays with three feedback texts each, drawn from the three compared approaches (\emph{Base DF}, \emph{Base R2F}, \emph{Single R2F}), for a total of 54 rated feedback texts.

\paragraph{Annotators}
The annotators were adult native speakers of German, recruited from the personal network of one of the co-authors. They participated voluntarily and without compensation. Before the study, we explained how their ratings would be used, and all annotators consented to this use.

\paragraph{Rating Criteria}
Annotators rated every feedback text on a 7-point Likert scale for each of the following criteria, worded as questions:
\begin{itemize}
	\item \textbf{Specificity}: Is the feedback specific to this essay, or only vague?
	\item \textbf{Actionability}: Does the feedback make clear what the next revision step is?
	\item \textbf{Prioritization}: Does the feedback text prioritize which issues need to be fixed first?
	\item \textbf{Manageability}: Is the feedback manageable for a 5th-/9th-grade student?
	\item \textbf{Overall Helpfulness}: How helpful is the feedback overall?
\end{itemize}

\paragraph{Agreement}
We report inter-annotator agreement per criterion using ordinal Krippendorff's $\alpha$, which uses Krippendorff's ordinal difference function for ordered categories, since the ratings are ordered Likert judgments. Agreement varied by criterion, with annotators aligning most strongly on prioritization (0.59) and manageability (0.58), followed by actionability (0.26), overall helpfulness (0.26), and specificity (0.25). We stress that high agreement is not the goal of evaluating the quality of generated text with multiple annotators: the limited inter-annotator agreement reflects the inherent subjectivity of assessing writing feedback, and our manual evaluation aims to capture this natural diversity of perception rather than force artificial agreement. Averaging these diverse perspectives yields a robust quality measure, supporting our comparison of feedback approaches.


\section{Additional Experiments}
\label{app:additional-experiments}

\begin{table}
	\setlength{\tabcolsep}{3.5pt}
	\centering
	\small
	\begin{tabular}{l c c c c}
		\toprule
		\bf Approach & $\emph{eff}^{\text{sim}}$ & \bf 95\% CI & \bf Diff. & \bf 95\% CI \\
		\midrule
		\multicolumn{5}{l}{\emph{LLaMA}} \\
		Base DF     & .112 & [.087, .136] & -- & -- \\
		Analysis DF & .101 & [.085, .117] & -- & -- \\
		Base R2F    & .101 & [.078, .123] & $-$.011 & [$-$.025, .002] \\
		Short R2F   & .101 & [.066, .135] & $-$.011 & [$-$.032, .009] \\
		Single R2F  & .186 & [.154, .218] & +.074$^\ddag$ & [.057, .092] \\
		Grouped R2F & .187 & [.157, .218] & +.075$^\ddag$ & [.059, .092] \\
		\addlinespace
		\multicolumn{5}{l}{\emph{MiniMax}} \\
		Base DF     & .107 & [.088, .127] & -- & -- \\
		Analysis DF & .094 & [.077, .110] & -- & -- \\
		Base R2F    & .100 & [.078, .122] & $-$.007 & [$-$.020, .006] \\
		Short R2F   & .103 & [.080, .127] & $-$.004 & [$-$.022, .014] \\
		Single R2F  & .170 & [.136, .203] & +.058$^\ddag$ & [.036, .080] \\
		Grouped R2F & .158 & [.127, .189] & +.047$^\ddag$ & [.026, .067] \\
		\bottomrule
	\end{tabular}
	\caption{Mean edit efficiency $\emph{eff}^{\text{sim}}$ over both school grades (Table~\ref{tab:feedback-eval}c) with 95\% bootstrap confidence intervals, and mean paired difference to \emph{Base DF} (\emph{Diff.}) with its 95\% confidence interval. $^\ddag$Significantly better than \emph{Base DF} (one-sided paired Wilcoxon signed-rank test, Holm-corrected, $p < .001$); all other tested differences are not significant (Holm-corrected $p = 1.00$). For MiniMax, \emph{Single} and \emph{Grouped R2F} cover 123 essays.}
	\label{tab:significance}
\end{table}

\paragraph{Significance of Automatic Results}
Table~\ref{tab:significance} reports 95\% confidence intervals for the edit efficiency in Table~\ref{tab:feedback-eval}(c), obtained from 10,000 essay-level bootstrap resamples, along with paired differences to \emph{Base DF}. We test whether each R2F approach yields higher edit efficiency than \emph{Base DF} with one-sided paired Wilcoxon signed-rank tests and apply Holm's correction across all 16 tests, which also cover a variant of \emph{eff} computed from the overall-quality scorer only. \emph{Single} and \emph{Grouped R2F} significantly outperform \emph{Base DF} for both models (Holm-corrected $p < .001$; overall-quality variant: $p \le .003$), while \emph{Base} and \emph{Short R2F} do not.

\begin{table}
	\setlength{\tabcolsep}{2.5pt}
	\centering
	\small
	\begin{tabular}{l cc cc cc}
		\toprule
		& \multicolumn{2}{c}{$\Delta_s^{\text{sim}}$} & \multicolumn{2}{c}{$\hat{d}^{\text{sim}}\!\downarrow$} & \multicolumn{2}{c}{$\emph{eff}^{\text{sim}}$} \\
		\cmidrule(lr){2-3} \cmidrule(lr){4-5} \cmidrule(lr){6-7}
		\bf Approach & \bf Exact & \bf Relax. & \bf Exact & \bf Relax. & \bf Exact & \bf Relax. \\
		\midrule
		\multicolumn{7}{l}{\emph{LLaMA}} \\
		Base DF     & .404 & .508 & .625 & .780 & .112 & .089 \\
		Analysis DF & \bf .551 & \bf .565 & .778 & .858 & .101 & .066 \\
		Base R2F    & .476 & .539 & .695 & .811 & .101 & .078 \\
		Short R2F   & .188 & .323 & \bf .319 & \bf .504 & .101 & .106 \\
		Single R2F  & .350 & .438 & .414 & .594 & .186$^\ddag$ & .152$^\ddag$ \\
		Grouped R2F & .402 & .494 & .487 & .636 & \bf .187$^\ddag$ & \bf .159$^\ddag$ \\
		\addlinespace
		\multicolumn{7}{l}{\emph{MiniMax}} \\
		Base DF     & .473 & .542 & .727 & .824 & .107 & .080 \\
		Analysis DF & \bf .531 & \bf .573 & .774 & .854 & .094 & .072 \\
		Base R2F    & .430 & .517 & .666 & .786 & .100 & .082 \\
		Short R2F   & .304 & .383 & .607 & .694 & .103 & .099 \\
		Single R2F  & .305 & .385 & \bf .431 & \bf .538 & \bf .170$^\ddag$ & \bf .160$^\ddag$ \\
		Grouped R2F & .326 & .401 & .442 & .556 & .158$^\ddag$ & .155$^\ddag$ \\
		\bottomrule
	\end{tabular}
	\caption{Simulated-student quality improvement ($\Delta_s^{\text{sim}}$), edit distance ($\hat{d}^{\text{sim}}$), and edit efficiency ($\emph{eff}^{\text{sim}}$) over both school grades when the student fixes exactly the issues in the feedback (\emph{Exa}ct; Table~\ref{tab:feedback-eval}c) or decides itself what to revise (\emph{Rel}axed). Best per model and condition in bold. $^\ddag$Significantly better than \emph{Base DF} (Holm-corrected $p < .001$). For MiniMax, \emph{Single} and \emph{Grouped R2F} cover 123 of the 132 test essays.}
	\label{tab:relaxed-results}
\end{table}

\paragraph{Relaxed Student Simulation}
Table~\ref{tab:relaxed-results} compares the simulated revisions under the original simulator instruction (\emph{Exact}) and the relaxed one (Appendix~\ref{app:student-simulation}) for the same feedback texts. The relaxed student revises more for all approaches, increasing both quality gain and edit distance. Since the additional quality gain does not offset the additional text change, efficiency drops for all approaches except LLaMA \emph{Short R2F}, but \emph{Single R2F} and \emph{Grouped R2F} remain the two most efficient approaches for both models. Their mean paired advantage over \emph{Base DF} is +.063 (95\% CI [.047, .080]) and +.070 ([.054, .089]) for LLaMA, and +.078 ([.057, .099]) and +.072 ([.054, .091]) for MiniMax (one-sided paired Wilcoxon signed-rank tests, Holm-corrected, all $p < .001$; CIs from 10,000 essay-level bootstrap resamples).

\paragraph{Feedback Length}
Table~\ref{tab:feedback-length} reports the mean length of the generated feedback per approach. We count words as contiguous sequences of letters and sentences by their final punctuation (.\,?\,!), after removing reasoning traces (\texttt{<think>} blocks) from the outputs. For LLaMA, the analysis-guided R2F approaches produce the shortest feedback, about as short as \emph{Short R2F}; for MiniMax, all approaches produce longer feedback, and the length differences between \emph{Base DF} and our approach are small.

\begin{table}
	\setlength{\tabcolsep}{5pt}
	\centering
	\small
	\begin{tabular}{l rr rr}
		\toprule
		& \multicolumn{2}{c}{\bf LLaMA} & \multicolumn{2}{c}{\bf MiniMax} \\
		\cmidrule(lr){2-3} \cmidrule(lr){4-5}
		\bf Approach & \bf Words & \bf Sent. & \bf Words & \bf Sent. \\
		\midrule
		Base DF     & 154 & 10.4 & 191 & 19.9 \\
		Analysis DF & 214 & 14.6 & 241 & 24.6 \\
		Base R2F    & 178 & 10.1 & 225 & 22.1 \\
		Short R2F   & 114 &  6.7 & 221 & 20.2 \\
		Single R2F  & 112 &  6.5 & 178 & 14.5 \\
		Grouped R2F & 122 &  7.2 & 187 & 15.5 \\
		\bottomrule
	\end{tabular}
	\caption{Mean length of the generated feedback in words and \emph{sent}ences per approach, over the 132 test essays. For MiniMax, \emph{Single} and \emph{Grouped R2F} cover 123 essays.}
	\label{tab:feedback-length}
\end{table}

\end{document}